\documentclass[cancers,submit,pdftex,moreauthors]{Definitions/mdpi} 
\firstpage{1} 
\pubvolume{1}
\issuenum{1}
\articlenumber{0}
\pubyear{2026}
\copyrightyear{2026}
\datereceived{ } 
\daterevised{ } 
\dateaccepted{ } 
\datepublished{ } 
\usepackage{mathtools}

\Title{Explainable Reinforcement Learning with Continuous Action Control for Automated Prostate Cancer Intensity Modulated Radiotherapy Planning}

\Author{Md Mainul Abrar $^{1,\dagger}$\orcidA{}, Girish Sunkadakatte Chandrappa $^{2,\dagger}$ and Yujie Chi $^{1,}$*}

\AuthorNames{Md Mainul Abrar, Girish Sunkadakatte Chandrappa and Yujie Chi}

\address{%
$^{1}$ \quad Department of Physics, The University of Texas at Arlington, Arlington, TX 76013, USA\\
$^{2}$ \quad Data Science Program, The University of Texas at Arlington, Arlington, TX 76013, USA\\
$^{\dagger}$ \quad Co-first authors with equally important contributions.
}

\corres{Correspondence: yujie.chi@uta.edu}

\abstract{Deep reinforcement learning (DRL) can automate the time-consuming trial-and-error adjustment of treatment planning parameters (TPPs) in inverse radiotherapy planning. However, existing DRL agents rely on discrete actions with predefined adjustment magnitudes, which limits planning efficiency. This study presents a continuous-action actor–critic with experience replay (cACER) agent for automated prostate intensity-modulated radiation therapy (IMRT) planning, together with a real-time explainable artificial intelligence (EXAI) module. Based on dose–volume histogram (DVH) inputs, the agent used a single action to select one of three TPPs, namely the weighting factors of the planning target volume (PTV), bladder, and rectum, together with its adjustment magnitude. At each planning step, the EXAI module used integrated gradients (IG) to quantify the contribution of each structure's DVH to the agent's decision, providing human planners with real-time interpretation of the planning process. Trained on a single patient, the agent was tested on 49 independent patients with five random TPP initializations per patient (245 cases) and compared with a discrete ACER agent. Both agents achieved a final plan score of 8.9 ± 0.5 out of 9, with 97.1\% of cases reaching the maximum score, while cACER required fewer planning steps ($4.3 \pm 2.1$ vs. $9.3 \pm 4.0,\ p < 0.001$). IG analysis showed how the structures violating the clinical criteria attributed to the agent's decisions. These results demonstrate that continuous actions can substantially improve the efficiency of DRL-based treatment planning without compromising plan quality, while the real-time EXAI module provides human planners with transparent interpretation of the agent's decisions.}


\usepackage{placeins}
\usepackage{longtable}
\usepackage{graphicx}
\usepackage{adjustbox}

\fancypagestyle{plain}{%
  \fancyhead{\null\vspace{8pt}}%
  \fancyfoot[L]{\fontsize{8}{8}\selectfont Version {\today} submitted to {\em \journalname}}%
  \fancyfoot[R]{}%
}

\let\linenumbers\relax

\begin{document}

\setcounter{section}{0} 



\section{Introduction}

In cancer radiotherapy, treatment planning remains a major bottleneck to efficient and effective clinical workflows. Cancer radiotherapy requires balancing tumor control with normal tissue sparing. However, the complexity of radiation energy deposition along the beam direction and the constraints from machine delivery freedoms make it extremely complex to achieve this balance. To address this issue, modern treatment planning systems (TPSs) use inverse planning to optimize a fluence map or machine parameters that delivers dose best satisfying the treatment objectives. However, because the optimization objective is only a surrogate for the clinical goals, its optimal solution does not necessarily yield a clinically acceptable plan. As a result, treatment planning typically requires an iterative trial-and-error process in which a human planner evaluates an intermediate plan, adjusts the treatment planning parameters (TPPs) of the objective function, and re-runs the TPS optimization until a clinically acceptable plan is achieved. This is time consuming and sensitive to individual planner's experience \cite{stephens2024reinforcement, yang2025automated}.

Several methodologies have been developed to improve the efficiency and quality of radiotherapy treatment planning, with multicriteria optimization (MCO) \cite{craft2013multi, breedveld2019multi} and knowledge-based planning (KBP) \cite{ge2019knowledge, momin2021knowledge} being two representative approaches. MCO can be broadly categorized into posteriori and priori approaches \cite{breedveld2019multi}. In a posteriori MCO, a set of Pareto-optimal plans is precomputed for each patient using either efficient fluence-based optimization, which may degrade plan quality after conversion into deliverable MLC segments \cite{craft2006approximating, monz2008pareto, craft2013deliverable}, or computationally demanding aperture-based optimization \cite{craft2013deliverable, bokrantz2012multicriteria}. In either case, the final plan is selected by manually navigating the Pareto surface and thus depends on the planner's experience. In contrast, a priori MCO specifies clinical preferences before optimization, for example, through lexicographic ordering or goal programming \cite{jee2007lexicographic, wilkens2007imrt}. Although this avoids precomputing a Pareto surface, clinical trade-offs are difficult to quantify in advance without knowing what is achievable for an individual patient. As a result, planners often need to adjust the priorities or goals and re-run the optimization by trial and error. KBP approaches instead extract planning knowledge from previously generated plans. Predictive models trained on historical plans estimate achievable dose-volume histograms (DVHs) or dose distributions for a new patient, and these predictions are then converted into patient-specific optimization objectives \cite{yuan2012quantitative, shiraishi2016knowledge, babier2020knowledge}. However, historical plans are not necessarily Pareto-optimal, so the predicted goals may not be optimal for a new patient \cite{breedveld2019multi}.

To address these challenges, recent work by our group and others has introduced deep reinforcement learning (DRL)-based automated treatment planning \cite{stephens2024reinforcement, sprouts2022development, shen2019intelligent}. By using deep neural networks (DNNs) to approximate policies and/or value functions over complex state spaces, DRL enables agents to learn optimal decision-making strategies through self-exploration in a dynamic environment \cite{mnih2015human}. When applied to radiotherapy, DRL functions as an autonomous virtual treatment planner (VTP) that directly operates a TPS for plan optimization. Within this framework, the DNN learns to map high-dimensional plan states (such as DVH curves) to TPP tuning actions that maximize cumulative reward. Existing implementations predominantly rely on deep Q-network (DQN) and actor-critic architectures, which shows promising performance in both planning efficiency and plan quality \cite{stephens2024reinforcement, sprouts2022development, shen2019intelligent,yang2025automated, yang2025reinforcement}. As an example, our recent study showed that a DRL agent trained just on a single patient anatomy can perform high-quality, highly efficient treatment planning across three independent datasets, demonstrating promising generalizability\cite{abrar2025actor}.

Despite this encouraging progress, current DRL-based auto-planners remain constrained by their reliance on discrete action spaces. While discrete models align naturally with DQN architectures and simplify the training process, they force the agent to adjust TPPs using fixed, predefined step sizes. This restricts TPP space exploration to a coarse parameter grid, which inherently limits planning efficiency and degrades fine-grained plan quality convergence. Beyond these mechanical inefficiencies, current frameworks largely lack interpretability. They operate as black boxes, which may raise concerns regarding clinical implementation safety, accountability, and potential AI bias \cite{abrar2025new}.

To overcome these inefficiencies, the main aim of this study is to develop a continuous-action-based DRL auto-planner integrated with a real-time action interpretation module. Specifically, we employed a continuous actor-critic with experience replay (cACER) network \cite{wang2017sample} to operate an in-house TPS for automatic treatment planning. Using prostate cancer intensity-modulated radiotherapy (IMRT) as our clinical testbed, we encoded a one-dimensional continuous action space to tune three TPPs. Furthermore, to address the black-box nature of AI, we engineered the agent to output real-time action explanations using an Integrated Gradients (IG)-based method \cite{sundararajan2017axiomatic}. To validate this framework, the agent was trained on a single patient anatomy and subsequently evaluated across 245 planning scenarios from 49 independent patient anatomies. Testing results showed that cACER achieved equivalent plan quality to the discrete ACER model but required significantly fewer planning steps. The IG module showed how different regions in the input state contribute to the cACER action prediction. Overall, this study demonstrates that continuous-action-based DRL can safely accelerate the iterative planning loop while the IG module provides the transparency required for clinical adoption.
\section{Materials and Methods}

\subsection{Overall Framework of the cACER Based Virtual Treatment Planner}
\begin{figure}[h]
    \centering
    \includegraphics[width=0.8\textwidth]{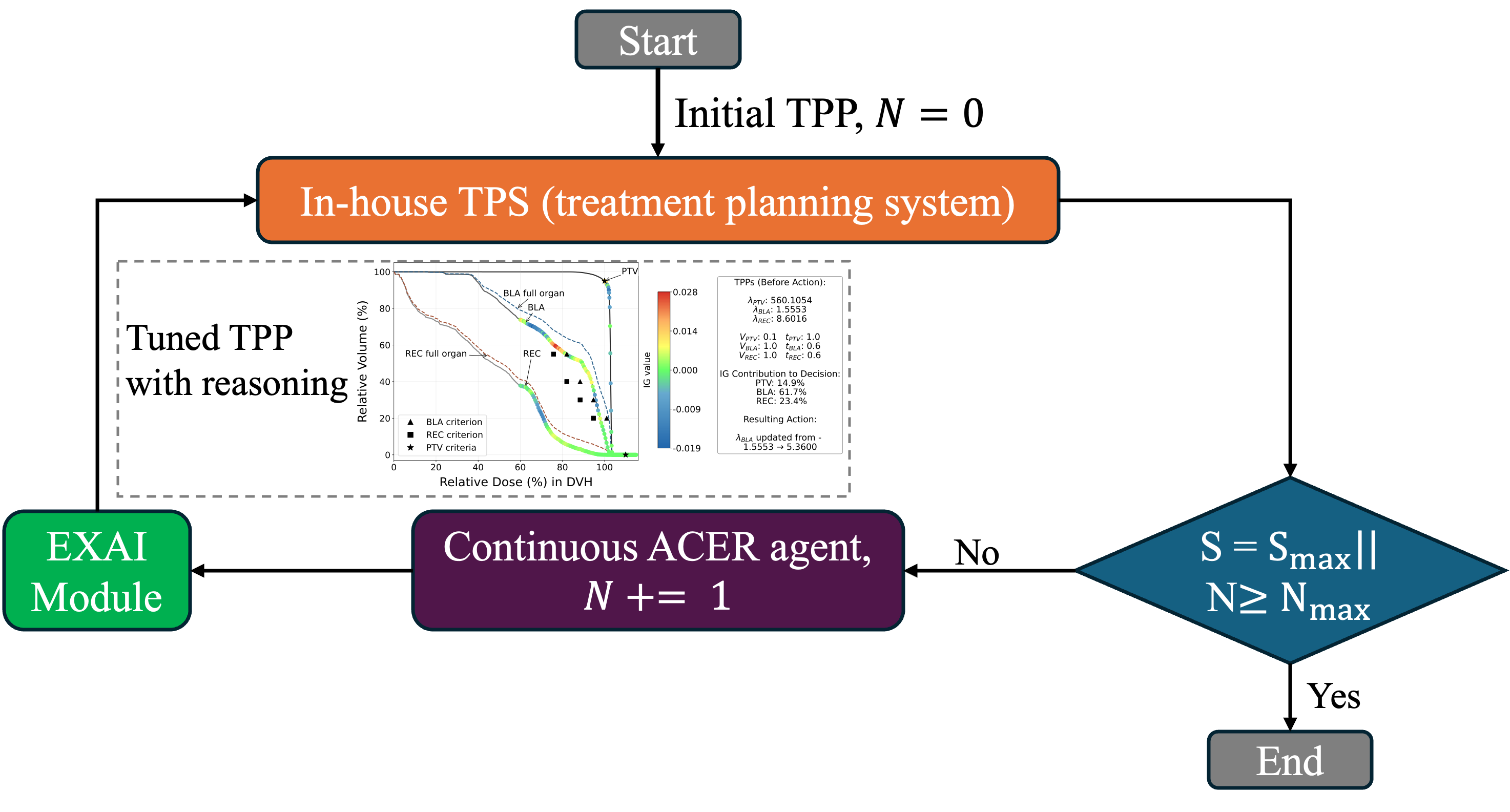}
    \caption{The workflow of the automatic treatment planning process. Here, “TPP” represents treatment planning parameter.}
    \label{fig:figure1}
\end{figure}

Figure \ref{fig:figure1} illustrates the overall workflow of the proposed cACER based VTP for automatic treatment planning. The framework consists of four principal components: an in-house TPS that performs inverse fluence map optimization; a plan-evaluation module that scores the generated plan; a cACER agent that takes the plan's DVH as its state input to generate TPP tuning decisions; and an explainable AI (EXAI) module that provides real-time action interpretation. The workflow begins with TPP initialization, followed by the generation of an initial plan by the in-house TPS. If the resulting plan achieves a suboptimal score, the cACER agent analyzes the current DVH to adjust the TPPs and returns them to the TPS, while the EXAI module simultaneously generates an explanation for the agent's action. This iterative cycle continues until the optimal plan score is achieved or the maximum number of allowed steps is reached.

\subsection{In-house Treatment Planning System}
We developed an in-house dose-volume constraint–based TPS \cite{sprouts2022development}, following the formulation described in the Varian Eclipse documentation \cite{varian2015eclipse}. For a treatment plan consisting of one target and $N$ OARs, the fluence-map optimization problem can be written as:
\begin{multline}
    \min \frac{1}{2}\|Mx-d_p\|_{-}^2
    + \frac{\lambda}{2}\|(Mx-t d_p)_{V_{\mathrm{PTV}}}\|_{+}^2
    + \sum_{i=1}^N \frac{\lambda_i}{2}\|(M_i x-t_i d_p)_{V_i}\|_{+}^2, \\
    \textrm{s.t. } x \geq 0,\quad D_{95\%}(Mx) = d_p.
\end{multline}\label{eq:TPS}

Here, $|\cdot|^2_-$ and $|\cdot|^2_+$ denote standard $l_2$ norms applied only to the negative and positive components, representing under-dose and over-dose penalties, respectively. The under-dose term is additionally constrained so that at least $95\%$ of the PTV receives the prescription dose. The relative contributions of the individual objective terms are controlled by the weighting parameters $\lambda$ and $\lambda_i$.
In the formulation, $M$ denotes the dose deposition matrix, $x$ is the beamlet intensity vector, and $d_p$ is the prescription dose. For the PTV over-dose term, $td_p$ specifies the upper dose threshold and $V_{\mathrm{PTV}}$ defines the fraction of the PTV volume included in the over-dose constraint. Likewise, $M_i$, $V_i$, and $t_i$ denote the corresponding dose deposition matrix, selected volume fraction, and threshold parameter for the $i$th OAR. The voxels included in $V_{\mathrm{PTV}}$ and $V_i$ are those receiving higher doses than the voxels outside the selected volume. In this objective function, $\lambda$, $\lambda_i$, $t$, $V$, $t_i$ and $V_i$ are tunable TPPs. Under each set of TPPs, the objective function is solved using the alternating direction method of multipliers (ADMM) method.

\subsection{The cACER Network Architecture and Training Principle}

\begin{figure}[h]
    \centering
    \includegraphics[width=1.0\textwidth]{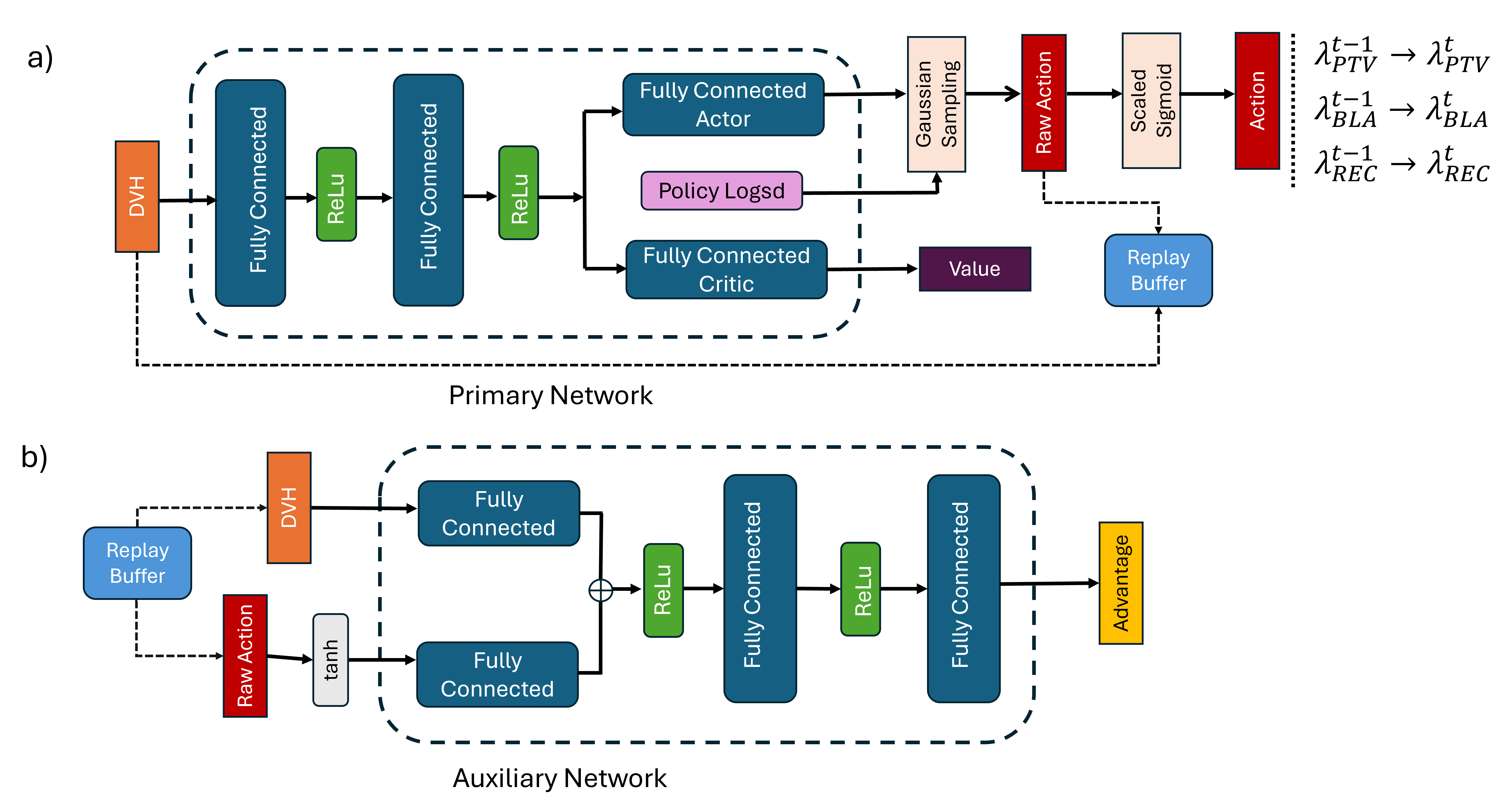}
    \caption{Continuous Actor-Critic with experience replay network architecture. Network (a) is the primary actor-critic network used in testing and training. Network (b) is the auxiliary advantage network used to help train the primary network.}
    \label{fig:figure2}
\end{figure}
The primary cACER architecture employs a shared feature extractor with two separate output heads for the policy and value function prediction as illustrated in figure \ref{fig:figure2} (a). For an input state tensor $s_t$, the data flows through two consecutive fully connected (FC) layers, each paired with a ReLU activation. The extracted feature representation then branches into a dense actor layer, which generates a one-dimensional policy mean $\mu(s_t)$, and a dense critic layer, which generates a one dimensional value $V(s_t)$. The policy mean and a learned state independent standard deviation $\sigma$ is used to generate a raw continuous action $a_t^{\mathrm{raw}}$ by Gaussian sampling. 
\[
a_t^{\mathrm{raw}} \sim \mathcal{N}\left(\mu(s_t), \sigma\right).
\]
Upon executing this action within the environment, the system transitions to a subsequent state $s_{t+1}$ with receiving a reward $r$.

To optimize the network's continuous policy ($\mu$, $\sigma$), several techniques were implemented to ensure stable training and prevent premature policy collapse \cite{wang2017sample}. To accelerate data collection, $N$ worker networks, initialized with parameters $\theta$, are deployed in parallel. Each worker interacts with an independent instance of the environment to accumulate transition experiences. Concurrently, an average policy network, initialized with parameters $\bar{\theta}$, is maintained to provide a stable reference, and its parameters are iteratively updated by the worker networks throughout the training process.To enable off-policy learning, an experience replay technique is utilized. During the agent's interaction with the environment, each transition tuple, the corresponding policy mean and policy log standard deviation $(s_t, a^{\mathrm{raw}}_t, r_t, s_{t+1}, \mu, \ln\sigma)$ are stored in a finite-capacity replay buffer. Sampling randomized mini-batches from this buffer breaks the temporal correlations between sequential states, thereby helping to stabilize the network parameter updates. To assist the policy update, an estimation of the state-action value function $Q(s_t, a^{\mathrm{raw}}_t)$ is needed. For this purpose, an auxiliary network is employed to compute the advantage function $A(s_t, a^{\mathrm{raw}}_t)$ for each sampled state-action pair, as shown in Figure \ref{fig:figure2}(b). The network takes the state tensor and the paired tanh-transformed raw action as inputs. These inputs first pass through independent FC layers before being merged via element-wise addition. The combined representation then passes sequentially through a ReLU activation, a hidden FC layer, and a second ReLU activation, followed by a terminal FC layer to generate the corresponding scalar advantage value. Finally, to maintain exploration and further prevent premature policy collapse, an entropy regularization term is incorporated into the overall loss function.

With all these components in place, the specific training procedure of the cACER network proceeds as follows.
\subsubsection{Q-value Estimation} 
At each time step $t$, during the on-policy exploration of the worker network, the primary network module outputs a policy mean $\mu(s_t)$ from which a raw action $a^{\mathrm{raw}}_t$ is sampled. During off-policy experience replay, a new policy mean $\mu_{\theta}(s_t)$, a value function $V_\theta (s_t)$ by the current primary network module and an advantage function $A_\theta(s_t, a^{\mathrm{raw}}_t)$ by the auxiliary network module are generated for every sampled state-action pair. The current policy mean $\mu_{\theta}(s_t)$ is used to sample $K$ more raw actions ($\tilde{a}^{\mathrm{raw}}$) which generate $K$ corresponding advantage values. The action-value $Q_\theta(s_t, a^{\mathrm{raw}}_t)$ corresponding to the state-action pair is generated according to the following equation:
\begin{equation}
Q_{\theta}(s_t,a^{\mathrm{raw}}_t)
=
V_{\theta}(s_t)
+
A_{\theta}(s_t,a^{\mathrm{raw}}_t)
-
\frac{1}{K}
\sum_{k=1}^{K}
A_{\theta}(s_t,\tilde{a}^{\mathrm{raw}}_k).
\label{Offline Q equation}
\end{equation}
The subtraction of the sampled mean advantage with a sample size of $K=5$ centers the advantage estimate.

\subsubsection{Importance Sampling}
To assist off-policy parameter update, an importance weight was calculated. This weight compares the probability of the replayed action under the current policy $\pi_{\theta}$ against the probability under the behavior policy $\mu$ that originally generated it:
\begin{equation}
\rho_t
=
\frac{
\pi_{\theta}(a^{\mathrm{raw}}_t \mid s_t)
}{
\mu(a^{\mathrm{raw}}_t \mid s_t)
}.
\end{equation}
To increase the stability of the loss function, this importance weight is truncated to create $\bar{\rho}_t = \min(c,\rho_t)$. 

\subsubsection{Training Objectives and Parameter Updates}
With the $Q$-value function computed and the importance sampling weight defined, we are ready to define the training objective for the network parameters, which is composed of the critic, actor, and entropy losses.

The critic loss minimizes the temporal-difference error using the Retrace algorithm to evaluate the actions:
\begin{align}
\mathcal{L}_{\mathrm{critic}} &= - \text{sg}\left( Q_t^{\mathrm{ret}} - Q_{\theta}(s_t,a^{\mathrm{raw}}_t) \right) Q_{\theta}(s_t,a^{\mathrm{raw}}_t) - \text{sg}\left(\min(1,\rho_t) \left( Q_t^{\mathrm{ret}} - Q_{\theta}(s_t,a^{\mathrm{raw}}_t) \right)\right) V_{\theta}(s_t).
\end{align}
Here, $\text{sg}(\cdot)$ denotes the stop-gradient operator, which treats its operand as a constant to prevent gradient propagation through the enclosed terms. This convention applies to all subsequent formulas. The Retrace target $Q_t^{\mathrm{ret}}$ and the off policy corrected return $Q_t^{opc}$ are initialized from the bootstrapped final state value and propagated backward through the replayed trajectory:
\begin{equation}
Q_t^{\mathrm{ret}} = r_t + \gamma Q_{t+1}^{\mathrm{ret}}, \label{Q_ret}
\end{equation}
\begin{equation}
Q_t^{\mathrm{opc}} = r_t + \gamma Q_{t+1}^{\mathrm{opc}}, \label{Q_opc}
\end{equation}

Using the critic's evaluations, the actor's parameter update is designed to increase the likelihood of actions with a positive corrected advantage. The actor loss is defined as:
\begin{align}
\mathcal{L}_{\mathrm{actor}}
&=-\text{sg}\left(\beta\bar{\rho}_t\left(Q_t^{\mathrm{opc}}-V_{\theta}(s_t)\right)\right)\ln \pi_{\theta}(a^{\mathrm{raw}}_t \mid s_t)\nonumber \\
&\quad-\text{sg}\left(\beta\left(1 -\frac{c}{\rho(\tilde{a}^{\mathrm{raw}}_t)}\right)_{+}\left(Q_{\theta}(s_t,\tilde{a}^{\mathrm{raw}}_t)-V_{\theta}(s_t)\right)\right)\ln \pi_{\theta}(\tilde{a}^{\mathrm{raw}}_t \mid s_t), \label{acer_loss}
\end{align}
where $\beta$ is the actor-loss weight, and the second term serves as a bias-correction mechanism to compensate for the truncated importance weights.

The entropy loss to prevent premature policy collapse has the form:
\begin{equation}
\mathcal{L}_{\mathrm{entropy}}
=
-\lambda_H
\left(
\ln \sigma
+
\frac{1}{2}\ln(2\pi e)
\right),
\end{equation}
where $\lambda_H$ controls the strength of entropy regularization. 

The complete training loss function is therefore
\begin{equation}
\mathcal{L}_{\mathrm{ACER}}
=
\mathcal{L}_{\mathrm{critic}}
+\mathcal{L}_{\mathrm{actor}}
+\mathcal{L}_{\mathrm{entropy}}.
\end{equation}

To minimize large policy changes, a trust region update is applied to the gradient of the actor loss with respect to the policy mean $g_\mu= \frac{\partial\mathcal{L}_{\mathrm{actor}}}{\partial\mu}$ and policy log standard deviation  $g_{\ln\sigma}=\frac{\partial\mathcal{L}_{\mathrm{actor}}}{\partial(\ln\sigma)}$ according to the equation \eqref{trust_region}
\begin{equation}
g_{\mathrm{tr}}
=
g
-
\max\left(
0,
\frac{g^{\top}k-\delta}{k^{\top}k}
\right)k
\label{trust_region}
\end{equation}

where $g$ is the actor gradient, $k$ is the gradient of the KL-divergence between the average policy network's policy and worker network's current policy computed with respect to the worker's current policy mean and standard deviation 
$\pi_{\bar{\theta}}=\mathcal{N}(\mu_{\bar{\theta}},\sigma_{\bar{\theta}}^{2})$ , and $\delta$ is the trust-region constraint.

After the gradient calculation for all types of loss functions at every step, the $Q^{\mathrm{ret}}$ and $Q^{\mathrm{opc}}$ are updated using the following equations
\begin{equation}
Q_t^{\mathrm{ret}} \leftarrow V_{\theta}(s_t) + \bar{\rho}_t \left( Q_t^{\mathrm{ret}} - Q_{\theta}(s_t,a^{\mathrm{raw}}_t) \right). \label{Q_ret_correction}
\end{equation} 
\begin{equation}
Q^{\mathrm{opc}}_t \leftarrow V_{\theta}(s_t) +\left(Q^{\mathrm{opc}}_{t} - Q_{\theta}(s_t,a^{\mathrm{raw}}_t) \right). \label{Q_opc_correction}
\end{equation}

The gradients are backpropagated, clipped, and applied to the worker network's parameters $\theta$ using RMSprop \cite{wang2017sample}. The average policy network is as $\bar{\theta}
\leftarrow\eta \bar{\theta}+(1-\eta)\theta$, where $\eta$ is the soft update rate.

\subsection{Application of cACER to Autonomous Treatment Planning}
\subsubsection{Planning Testbed}
Aligning with our previous development efforts \cite{sprouts2022development, abrar2025actor, abrar2025new}, we continued to use prostate cancer IMRT with one PTV and two OARs (bladder and rectum, $N=2$) as our planning testbed. A seven-beam configuration with beam angles of $0^\circ, 32^\circ, 64^\circ, 96^\circ, 264^\circ, 296^\circ$, and $328^\circ$ was utilized. While the in-house TPS handled the low-level fluence map optimization via ADMM, the overall auto-planning goal of the cACER agent was to intelligently tune the TPPs to generate a satisfying plan. For this purpose, we designed a prostate IMRT dose-volume evaluation list that is slightly stricter than that established by the ProKnow scoring system (ProKnow Systems, Sanford, FL, USA) as shown in Table \ref{tab:dose-criteria}.

\begin{table}[ht]
\centering
\caption{The dose-volume criteria originated from the planIQ scoring system used in this study.}
\label{tab:dose-criteria}

\renewcommand{\arraystretch}{1.5}
\setlength{\tabcolsep}{4pt}
\small
\begin{tabular}{cccc|cccc|c}
\hline
\multicolumn{4}{c|}{Bladder} &
\multicolumn{4}{c|}{Rectum} &
\multicolumn{1}{c}{PTV} \\
\hline
$V_{100.6\%}$ &
$V_{94.3\%}$ &
$V_{88.1\%}$ &
$V_{81.2\%}$ &
$V_{94.3\%}$ &
$V_{88.1\%}$ &
$V_{81.2\%}$ &
$V_{75.5\%}$ &
\centering  $D_\mathrm{0.03cc}$
\arraybackslash
\\
\hline
$<15\%$ &
$<25\%$ &
$<35\%$ &
$<50\%$ &
$<15\%$ &
$<25\%$ &
$<35\%$ &
$<50\%$ &
\centering
$< 107\%$
\arraybackslash
\\
\hline
\end{tabular}
\end{table}
With one PTV and two OARs, we have nine total TPPs to tune as shown in Eq. \ref{eq:TPS}. However, our previous investigation reveals that approximately $90\%$ of high-quality plans could be achieved by fixing six TPPs ($V$'s and $t$'s) and only varying the objective weighting parameters ($\lambda$'s) across different cases \cite{abrar2025new}. To enhance training efficiency and reduce the dimensionality of the agent's action space, we fixed these six TPPs to the baseline values and tasked the cACER agent to exclusively tune the three $\lambda$'s.

\subsubsection{Implementation, Training, and Testing of the cACER Agent}
cACER agent receives DVHs as state input. Each DVH curve is sampled at 100 discrete points. With three structures evaluated (PTV, bladder, and rectum), this forms a $300$-dimensional state tensor: $s_t = [\mathrm{DVH_{PTV}}, \mathrm{DVH_{BLA}}, \mathrm{DVH_{REC}}]
\in \mathbb{R}^{300}.$ 

To map the raw network predictions to valid TPP adjustments, we constrain the raw action output $a_t^{\mathrm{raw}}$ into a bounded action $a_t$ using a sigmoid transformation:
\[
a_t = a_{\min} + (a_{\max} - a_{\min})
\operatorname{sigmoid}\left(a_t^{\mathrm{raw}}\right),
\]
where $a_{\min}=0$ and $a_{\max}=3$ are the predefined lower and upper bounds. The resulting bounded action $a_t$ is subsequently converted into the corresponding TPP update rule, as detailed in Table \ref{tab:tpp-update}. The action range is divided into three equal intervals, each corresponding to one weighting factor. The interval in which $a_t$ falls determines which TPP is adjusted, and the position of $a_t$ within that interval determines the multiplicative factor applied to it, ranging continuously from 0 to 5,  allowing both increasing and decreasing of each parameter. A lower bound of 0.01 is applied to each TPP to prevent its weighting from becoming negligibly small. The action value 0 is excluded from contributing to $\lambda_{\mathrm{PTV}}$ update to keep consistency among action range characteristics corresponding to all three TPPs. 

\begin{table}[ht]
\centering
\caption{Action ranges and corresponding TPP update rules.}
\label{tab:tpp-update}
\renewcommand{\arraystretch}{1.5}
\setlength{\tabcolsep}{8pt}
\small
\begin{tabular}{c|c|c}
\hline
\shortstack{Action Range} &
\shortstack{Selected TPP} &
\shortstack{Updated TPP Value} \\
\hline
$0 < a_t \leq 1$ & $\lambda_\mathrm{PTV}$ &
\shortstack{$\lambda_\mathrm{PTV}^{t} = $ $\max[0.01,5a_t\lambda_\mathrm{PTV}^{t-1}]$} \\

$1 < a_t \leq 2$ & $\lambda_\mathrm{BLA}$ &
\shortstack{$\lambda_\mathrm{BLA}^{t} =$ $\max[0.01,5(a_t-1)\lambda_\mathrm{BLA}^{t-1}$}] \\

$2 < a_t \leq 3$ & $\lambda_\mathrm{REC}$ & 
\shortstack{$\lambda_\mathrm{REC}^{t} = $ $\max[0.01,5(a_t-2)\lambda_\mathrm{REC}^{t-1}]$} \\
\hline
\end{tabular}
\end{table}

To guide the cACER agent toward effective TPP adjustments, the immediate reward is formulated as the step-wise change in plan quality, determined via the ProKnow scoring criteria: $r_t = \psi(s_{t+1}) - \psi(s_t)$, where $\psi(s)$ denotes the quality evaluation of the plan at state $s$. The total return is then computed as: $R_t = \sum_{i=t}^{t_{\mathrm{epi}}} \gamma^{i-t} r_i$, reflecting the accumulated reward across all future tuning steps in that episode.

\begin{table}[ht]
\centering
\caption{Training, validation, and action-space parameters used for the cACER agent.}
\label{tab:continuous_acer_parameters}
\small
\renewcommand{\arraystretch}{1.2}
\setlength{\tabcolsep}{5pt}
\begin{tabular}{p{0.33\textwidth} l p{0.38\textwidth} l}
\hline
\textbf{Parameter} & \textbf{Value} &
\textbf{Parameter} & \textbf{Value} \\
\hline

Learning rate & $5\times 10^{-4}$ &
Entropy regularization weight $\lambda_H$ & $0.001$ \\

RMSprop alpha & $0.99$ &
Maximum replay size & $200$ \\

RMSprop epsilon & $1\times 10^{-8}$ &
Actor-loss weight $\beta$ & $0.1$ \\

RMSprop momentum & $0.0$ &
Ornstein--Uhlenbeck noise scale & $5$ \\

Replay buffer size & $2,000$ &
Initial Ornstein--Uhlenbeck noise ratio & $1.0$ \\

Replay start episode & $100$ &
Number of exploration episodes & $50$ \\

Truncation parameter $c$ & $5$ &
Initial policy standard deviation & $1.0$ \\

Discount factor $\gamma$ & $0.99$ &
Maximum gradient norm & $1.0$ \\

Replay ratio & $4$ &
Maximum steps per episode& $20$ \\

Maximum number of episodes & $10,000$ &
Maximum steps before update & $20$ \\

Number of worker agents & $2$ &
Off-policy minibatch size & $16$ \\

Trust-region constraint $\delta$ & $1.0$ &
Action range $[a_\mathrm{min}, a_\mathrm{max}]$ & $[0.0, 3.0]$ \\

Trust-region decay $\eta$ & $0.99$ &
Action dimension & $1$ \\
\hline
\end{tabular}
\end{table}

With the planning environment configured, the cACER network was trained over 10,000 episodes with each episode capped at 20 treatment-planning steps. To accelerate experience gathering, two asynchronous worker agents are utilized. To ensure the agent learns to generalize from diverse starting conditions, the three tunable TPPs are randomly initialized at the beginning of each training episode. 

During the early stages of training, Ornstein-Uhlenbeck (OU) noise is added to the stochastic Gaussian sampling of the raw actions to encourage broad exploration of the continuous TPP space. The contribution of this noise is progressively decayed over the first 50 episodes, smoothly shifting trajectory generation from exploratory behavior toward the learned policy.

Experience replay is activated at episode 100, storing complete episode trajectories in an episodic replay buffer with a maximum capacity of 2,000 trajectories. Off-policy updates utilize minibatches of up to 16 replayed trajectories, with the number of replay updates per on-policy episode sampled from a Poisson distribution with a mean of 4. Finally, entropy regularization with a coefficient of $10^{-3}$ is applied to prevent the premature collapse of the stochastic policy. The complete set of network hyperparameters is provided in Table \ref{tab:continuous_acer_parameters}.

The agent was trained on one, validated on two, and tested on 49 independent patient anatomies. These cohorts correspond exactly to the training set and Test Group 1 detailed in Table 5 of our previous study \cite{abrar2025actor}. While the TPP tuning actions are sampled from a Gaussian distribution during training, the agent relies on a deterministic policy during validation and testing to generate these actions according to $a_t^{\mathrm{determine}}
=(a_\mathrm{max}-a_\mathrm{min})\,\operatorname{sigmoid}\left[\mu_{\theta}(s_t)\right]$. Training convergence was monitored using the policy entropy, $\mathcal{H}=\frac{1}{2}\ln(2\pi e) + \ln\sigma \quad \text{(nats)}$, together with the mean plan score and number of planning steps of the two validation patients, evaluated every 50 training episodes.



During testing, the cACER agent was compared with the discrete ACER agent \cite{abrar2025actor} on the same patient cohort. Each test patient was planned from five random TPP initializations, yielding 245 planning scenarios. For each scenario, we recorded the initial and final plan scores ($\mathrm{S}_i$ and $\mathrm{S}_f$), the number of planning steps ($N_\mathrm{steps}$), and whether the maximum score of 9 was reached. Differences in $\mathrm{S}_f$ and $N_\mathrm{steps}$ between the two agents were assessed using the Wilcoxon signed-rank test. The wall-clock times of network action selection and of each TPS optimization step were also recorded. To examine dosimetric differences not captured by the plan score, we also compared the DVH metrics of the plans generated by the two agents, together with their final TPP values to assess how each agent balanced target and OAR priorities.

\subsection{The Explainable AI Module}
Following the training of the cACER agent, we applied the IG method \cite{sundararajan2017axiomatic} to quantify the contribution of individual DVH features to the agent's action predictions. This analysis serves a dual purpose. First, it reveals the agent's underlying decision-making rationale for the observed planning performance. Second, it functions as a real-time interpretability tool, allowing human planners to clearly discern the causal link between the intermediate plan state and the subsequent TPP tuning action by the agent.

Originally proposed by \citeauthor{sundararajan2017axiomatic}, the IG method quantifies the contribution of each input feature $x_i$ to the prediction $F(x)$ of a deep network, represented by function $F: \mathbb{R}^n \rightarrow [0, 1]$ for an input $x = (x_1, \ldots, x_n) \in \mathbb{R}^n$. This contribution is measured relative to a baseline input $x'$, which represents a neutral state lacking distinct predictive information. 

In our application, we define $x_i$ as an element of the DVH input tensor and $F(x)$ as the scaled continuous action:
\[
F(x) = (a_\mathrm{max}-a_\mathrm{min})\,\mathrm{sigmoid}\,\left[\mu_{\theta}(x)\right].
\]
Accordingly, the IG attribution from feature $x_i$ to the prediction $F(x)$ is computed as:
\[
\mathrm{IG}_i(x,x^{\prime})
=
\left(x_i-x_i^{\prime}\right)
\int_{0}^{1}
\frac{
\partial F\!\left(x^{\prime}+\alpha(x-x^{\prime})\right)
}{\partial x_i}\, d\alpha
\approx
\left(x_i-x_i^{\prime}\right)
\frac{1}{m}
\sum_{k=1}^{m}
\frac{
\partial F\!\left(
x^{\prime}+\frac{k}{m}(x-x^{\prime})
\right)
}{
\partial x_i
}.
\]
Here, $x'=\mathbf{0}_{300\times 1}$ corresponds to all-zero baseline DVH input, and $m=64$ is the total interpolation steps to approximate the integral. The calculation is performed sequentially using a right endpoint Riemann approximation. 

According to the completeness property of IG, we have
\begin{equation}
F(x)-F(x')
=
\sum_{i=1}^{300}
\mathrm{IG}_i=
\mathrm{IG_{PTV}}+\mathrm{IG_{REC}}+\mathrm{IG_{BLA}}.
\end{equation}
Here, the first equality indicates that the shift in the action prediction, relative to the baseline, equals the sum of IG attributions over all input features. In the second equality, we group these feature-level IG contributions into structure-wise components to isolate the respective influences of the PTV, bladder (BLA), and rectum (REC), where the attribution for a given organ structure $K$ is defined as $\mathrm{IG}_K = \sum_{i \in K} \mathrm{IG}_i$. Based on this decomposition, we further define the percent structure-wise IG attribution from structure $K$ as


\begin{equation}
    \mathrm{IG_{K,\ \%}} = \frac{|\mathrm{IG_{K}}|}{\sum_{L=1}^{3}|\mathrm{IG}_L|}\times 100.
\end{equation}

Applying these formulations, we engineered real-time interpretability feedback for cACER's TPP tuning action predictions during planning. To achieve this, we present a feature-level color map visually to denote the IG attributions from the input DVH state, illustrating how each region along the DVH curve influences the prediction. Alongside this, we display the percent structure-wise IG contributions as text output, providing the human planner with clear insights into the network's focus.

Beyond real-time feedback, we used IG analysis to quantitatively evaluate the rationale behind the network's decisions. First, we assessed overall action reasonability by correlating percent structure-wise IG contributions with the predicted actions and the resulting dosimetric improvements. Second, because the agent is trained to maximize cumulative reward, a rational agent should resolve dose violations efficiently regardless of their complexity. We evaluated this behavior with three analyses. (1) We examined the correlation between TPP tuning action magnitude and the scale of the dose violation. (2) We assessed the corresponding planning efficiency by computing the absolute difference between the actual number of planning steps and the ideal number, defined as 
\begin{equation}
N_\mathrm{ideal}=\sum_{j} n_j,
\qquad
n_j =
\begin{cases}
\left\lceil \log_{\delta_{\max}}\!\left(\mathrm{TPP}_{f,j}/\mathrm{TPP}_{i,j}\right) \right\rceil, & \mathrm{TPP}_{f,j} \geq \mathrm{TPP}_{i,j},\\[4pt]
1, & \mathrm{TPP}_{f,j} < \mathrm{TPP}_{i,j},
\end{cases}
\end{equation}
where $\mathrm{TPP}_{i,j}$ and $\mathrm{TPP}_{f,j}$ are the initial and final values of the $j$-th TPP, and $\delta_{\max}$ is the maximum multiplicative factor allowed per step ($\delta_{\max} = 5$). Since the multiplicative factor can take any value in $(0, 5]$ and the TPP is bounded below by 0.01, any final value between this lower bound and the initial value can be reached in a single step. An increase, in contrast, is limited to a factor of $\delta_{\max}$ per step. $N_\mathrm{ideal}$ is therefore the minimum number of steps required to adjust each TPP directly from its initial to its final value. (3) We decomposed each action into absolute structure-wise IG contributions to examine how the network distributes its attribution across structures under different dose violation scales. Through these analyses, we aim to tell whether the agent learned a systematic planning strategy that adapts to different planning scenarios. To keep consistency among the three above mentioned analyses, they use cases where the final score is 9 and the initial step taken is to increase $\lambda_{PTV}$. For PTV violation for these analyses, we have used the lower bound of dose threshold for PTV scoring ($107\%$) as the reference point.
\section{Results}
\subsection{ Training Convergence}
\begin{figure}
    \centering
    \includegraphics[width=1.0\linewidth]{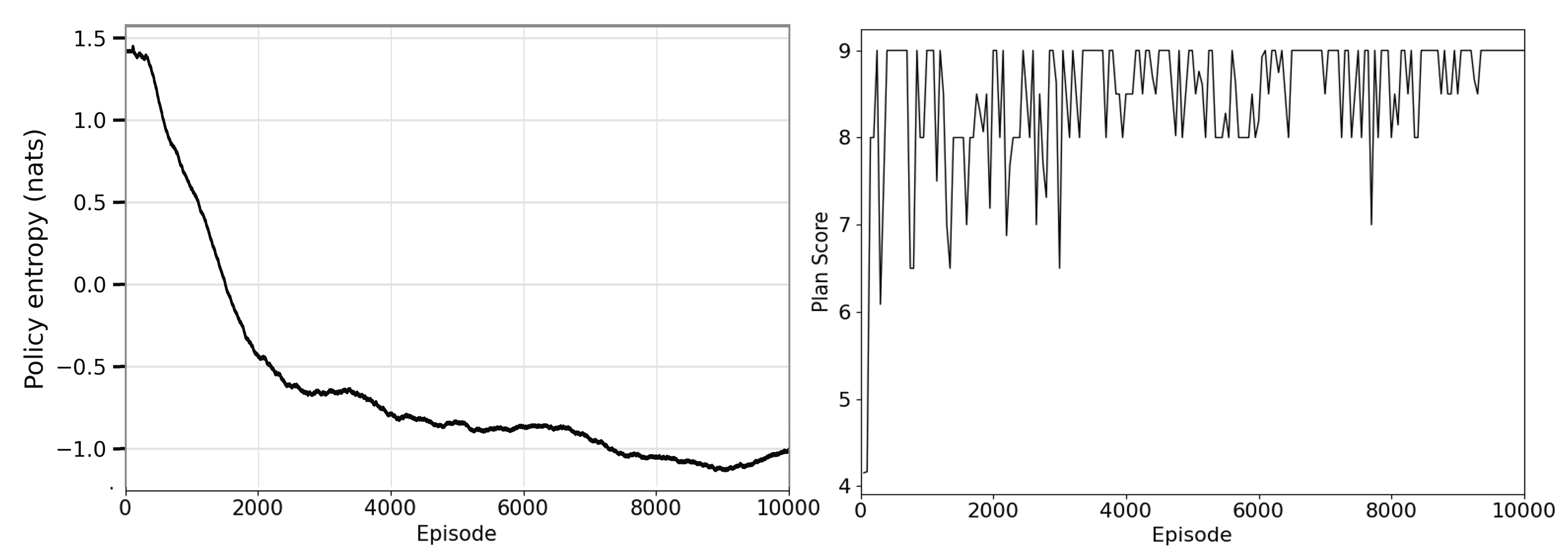}
    \caption{Policy entropy (left) and mean final plan score on the validation patients (right) during training of cACER.}
    \label{fig:convergence}
\end{figure}

Figure~\ref{fig:convergence} shows the training convergence of cACER. The policy entropy dropped rapidly over the first ~2500 episodes and then gradually stabilized at approximately $-1.0$ nats (Figure~\ref{fig:convergence}, left), corresponding to a decrease in the Gaussian policy's standard deviation from 1.0 to about 0.08. This gradual convergence to a nonzero level indicates that the policy became consistent in its action selection without premature collapse, as encouraged by the entropy regularization.

Figure~\ref{fig:convergence} (right) shows the mean final plan score of the validation cases over the course of training. The score rose rapidly from approximately 4 to 8--9 within the first few hundred episodes. It then fluctuated through the intermediate phase of training before stabilizing near the maximum value. Over episodes 9050--10000, the mean validation score was $8.96 \pm 0.13$, and from episode 9350 onward, both validation patients reached the maximum score of 9 in every evaluation. Planning efficiency also improved with training, with the mean number of planning steps decreasing from 11.45 in episodes 50--1000 to 5.10 in episodes 9050--10000. 

\begin{table}[H]
\centering
\small
\caption{Test performance of the continuous (cACER) and 
discrete ACER agents on 49 prostate cancer patients with 
five independent TPP initializations per patient (245 cases).}
\label{tab:plan result}
\begin{tabular}{cccccccc}
\hline
Agent & Total Cases & $\mathrm{Score}_i$ & $\mathrm{Score}_f$ 
& $P_9$ (\%) & $N_{\mathrm{steps}}$ 
& $p_{\mathrm{steps}}$ & $N_{\mathrm{ideal}}$ \\
\hline
Continuous 
& \multirow{2}{*}{245} 
& \multirow{2}{*}{$7.9 \pm 0.5$} 
& $8.9 \pm 0.5$ 
& 97.1 
& $4.3 \pm 2.1$ 
& \multirow{2}{*}{$4.1\times10^{-40}$} 
& $3.1 \pm 1.2$ \\
Discrete 
& 
& 
& $8.9 \pm 0.5$ 
& 97.1 
& $9.3 \pm 4.0$ 
& 
& $8.1 \pm 3.3$ \\
\hline
\end{tabular}
\begin{minipage}{\linewidth}
\fontsize{9}{10}\selectfont
\end{minipage}
\end{table}
Based on the validation results, we selected the agent from training episode 9550 for testing. Table \ref{tab:plan result} shows the test results of cACER and their comparison with those of discrete ACER. Across the 245 testing cases, cACER improved the mean plan score from $7.9 \pm 0.5$ to $8.9 \pm 0.5$ and $97.1\%$ of the final plans reached the maximum plan score of 9. Discrete ACER achieved the same mean final plan score and percent of cases reaching 9. Wilcoxon signed-rank test found no statistically significant difference in plan score between the two agents. However, cACER required substantially fewer planning steps to generate these plans ($4.3 \pm 2.1$ vs. $9.3 \pm 4.0$; $p = 4.1\times10^{-40}$, Wilcoxon signed-rank test ). The ideal number of steps also differed substantially between the two agents ($3.1 \pm 1.2$ for cACER vs. $8.1 \pm 3.3$ for discrete ACER). Observing both agents required approximately 1.2 additional planning steps than their respective ideal, the efficiency gain of cACER could be attributed to its flexibility to make large adjustments per step. For both agents, the wall-clock time for the network to select an action was approximately $3\times10^{-4}$~s per planning step, whereas each TPS optimization step took $7.4\pm 2.7$~s. So the reduction in planning steps translates directly into shorter overall planning time. These results indicate that cACER achieves higher planning efficiency than discrete ACER while maintaining comparable plan quality.

\begin{figure}[H]
    \centering
    \includegraphics[width=1.05\textwidth]{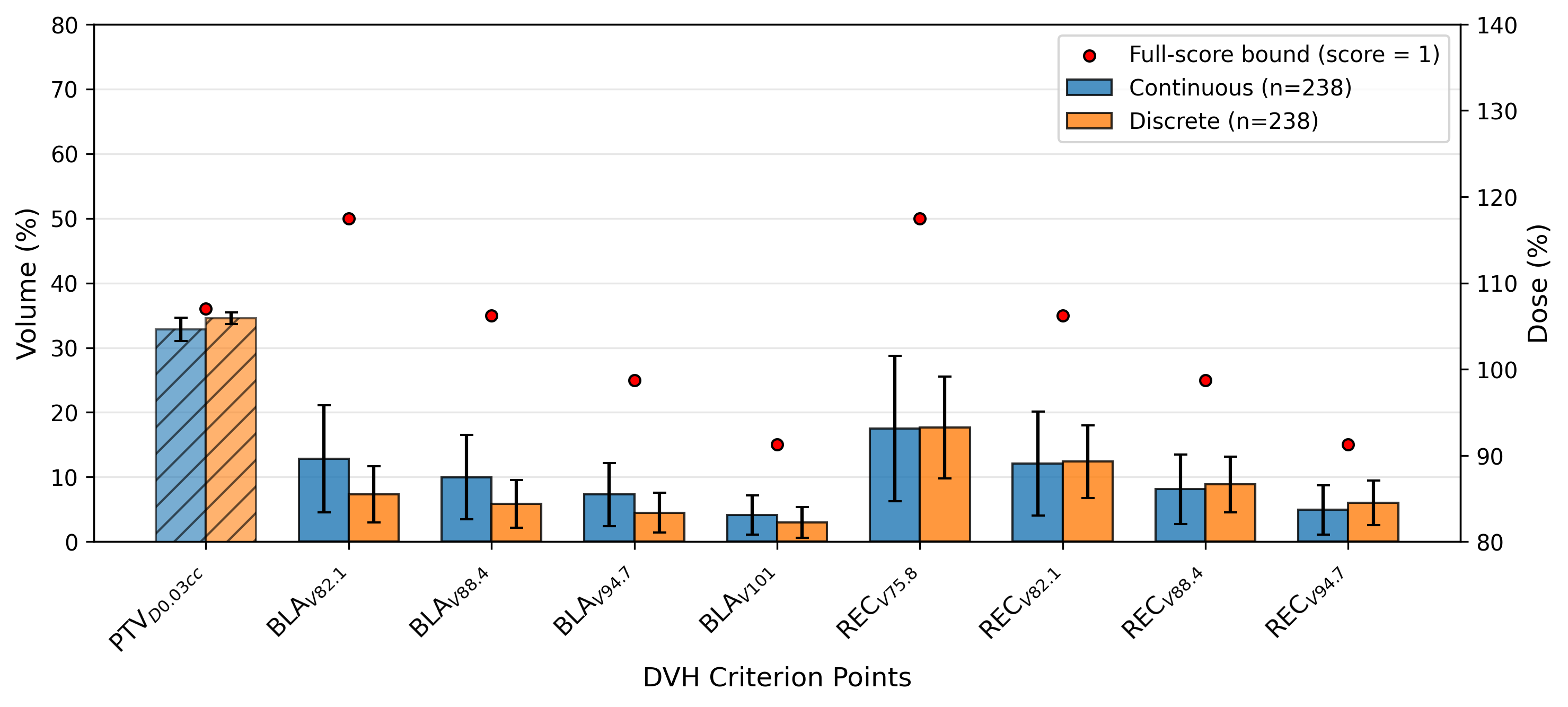}
    \caption{Comparison of dose–volume histogram (DVH) metrics between the continuous (cACER) and discrete ACER agents. Bars show mean values across the test cases, and error bars indicate the standard deviation. The PTV near-maximum dose (D$_{0.03\text{cc}}$; hatched bars) is plotted on the right y-axis (dose, \% of prescription). Bladder (BLA) and rectum (REC) metrics are plotted on the left y-axis, where V$_x$ is the percentage of the organ volume receiving at least $x$\% of the prescription dose. Red markers indicate the corresponding ProKnow clinical evaluation criteria.}
    \label{fig:dose trade-off}
\end{figure}

 To examine dosimetric differences not captured by the plan score, Figure~\ref{fig:dose trade-off} compares the mean DVH metrics of the test plans generated by cACER and discrete ACER. cACER achieved a slightly lower PTV near-maximum dose than discrete ACER (104.5\% vs. 106\% for D$_{0.03\text{cc}}$, both below the 107\% dose criterion) and slightly lower rectal DVH values in the high-dose region. In contrast, cACER plans showed moderately larger percentages of bladder volume receiving at least the evaluated dose levels, particularly at lower dose levels (e.g., 13\% vs. 8\% for V$_{82.1}$, both well below the 50\% volume criterion). These results suggest that the two agents converged to different but acceptable trade-offs between target dose homogeneity and OAR sparing, with cACER placing greater priority on controlling PTV hot spots.

\begin{figure}[H]
    \centering
    \includegraphics[width=1.05\textwidth]{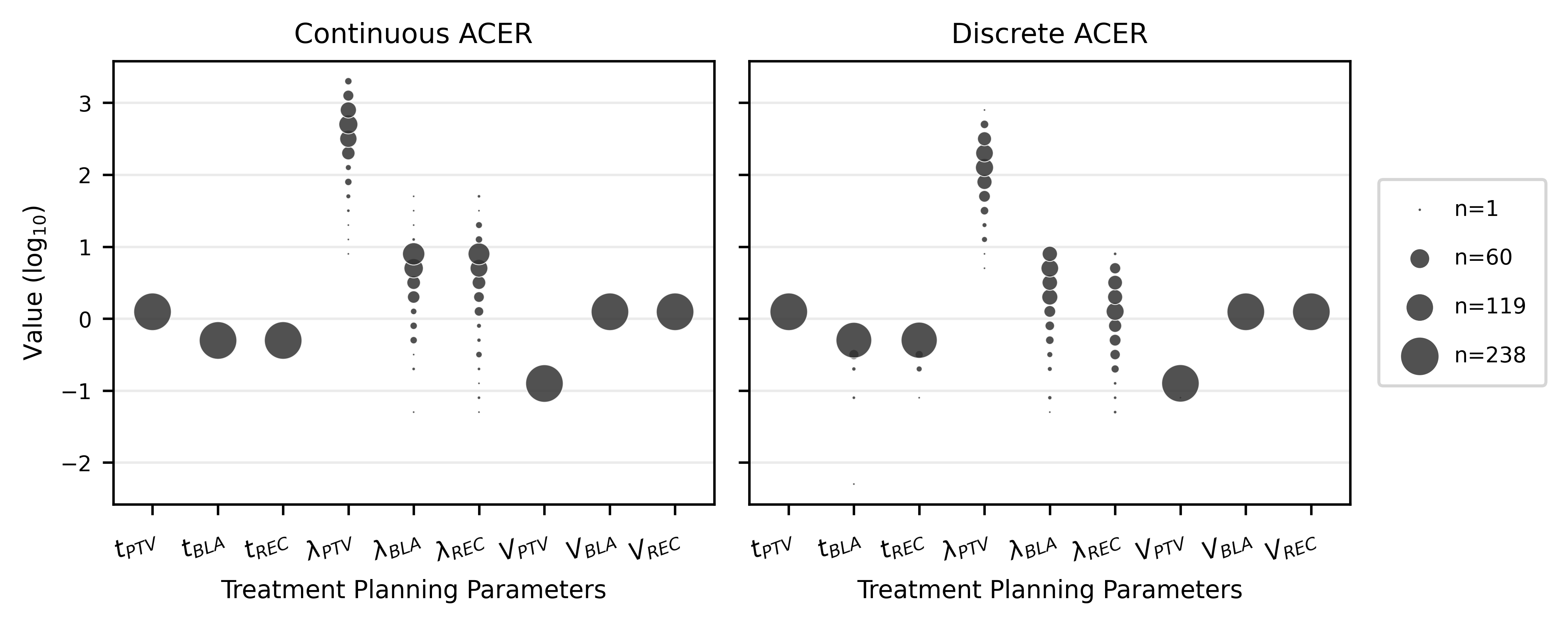}
    \caption{Distributions of the final TPPs for the test cases obtained by (a) cACER and (b) discrete ACER \cite{abrar2025actor}. Values are shown on a log$_{10}$ scale, and marker size indicates the number of cases. The dose-threshold ($t$) and volume ($V$) parameters were fixed at the start of planning; only the weighting factors $\lambda_\mathrm{PTV}$, $\lambda_\mathrm{BLA}$ and $\lambda_\mathrm{REC}$ were adjusted.}
    \label{fig:figure4}
\end{figure}

Figure~\ref{fig:figure4} then illustrates the distribution of final TPPs obtained using the cACER policy vs the discrete ACER across all test cases. The two agents differed mainly in $\lambda_\mathrm{PTV}$. cACER converged to values roughly an order of magnitude higher than discrete ACER and spanning a slightly wider range, whereas $\lambda_\mathrm{BLA}$ and $\lambda_\mathrm{REC}$ were concentrated in similar ranges for both agents. Because the optimization depends on the relative rather than absolute weights, the higher $\lambda_\mathrm{PTV}$ reflects a greater priority on the PTV relative to the OARs, consistent with the lower PTV near-maximum dose and higher bladder DVH values of cACER plans (Figure \ref{fig:dose trade-off}).


\subsection{Explainable AI Results}
In the IG analysis, the baseline DVH input produces an action of $a = 1.49$, close to the midpoint of the sigmoid output range. According to Table~\ref{tab:tpp-update}, this action corresponds to multiplying $\lambda_\mathrm{BLA}$ by 2.45. A positive IG value therefore indicates that the input feature shifts the action above 1.49, toward a larger increase in $\lambda_\mathrm{BLA}$ or toward adjusting $\lambda_\mathrm{REC}$. Conversely, a negative IG value indicates that the feature shifts the action below 1.49, toward a smaller increase or a decrease in $\lambda_\mathrm{BLA}$, or toward adjusting $\lambda_\mathrm{PTV}$. Thus, the sign of an individual IG value reflects the direction in which that feature shifts the action, whereas the final action is determined by the baseline action plus the sum of all feature attributions.

\begin{figure}[!htbp]
    \centering
    \makebox[\columnwidth][c]{%
        \begin{minipage}[c]{0.09\columnwidth}
        \end{minipage}%
        \begin{minipage}[c]{0.57\columnwidth}
            \centering
            \makebox[\linewidth][c]{%
                \makebox[0.54\linewidth][c]{%
                    \hspace*{3.5 cm}%
                    \begin{tabular}{c}
                        \scriptsize\bfseries Pre-action DVH with IG
                    \end{tabular}%
                }%
                \makebox[0.46\linewidth][c]{%
                    \hspace*{3.75 cm}%
                    \begin{tabular}{c}
                        \scriptsize\bfseries IG-based action\\
                        \scriptsize\bfseries interpretation\\
                    \end{tabular}%
                }%
            }%
        \end{minipage}%
        \hfill
        \begin{minipage}[c]{0.33\columnwidth}
            \centering
            \hspace*{0.5 cm}%
            {\scriptsize\bfseries Post-action DVH}
        \end{minipage}%
    }

    \par\vspace{0.15cm}

    \makebox[\columnwidth][c]{%
        \begin{minipage}[c]{0.09\columnwidth}
            \centering
            {\scriptsize\bfseries Early-stage}
        \end{minipage}%
        \begin{minipage}[c]{0.57\columnwidth}
            \centering
            \includegraphics[width=\linewidth]{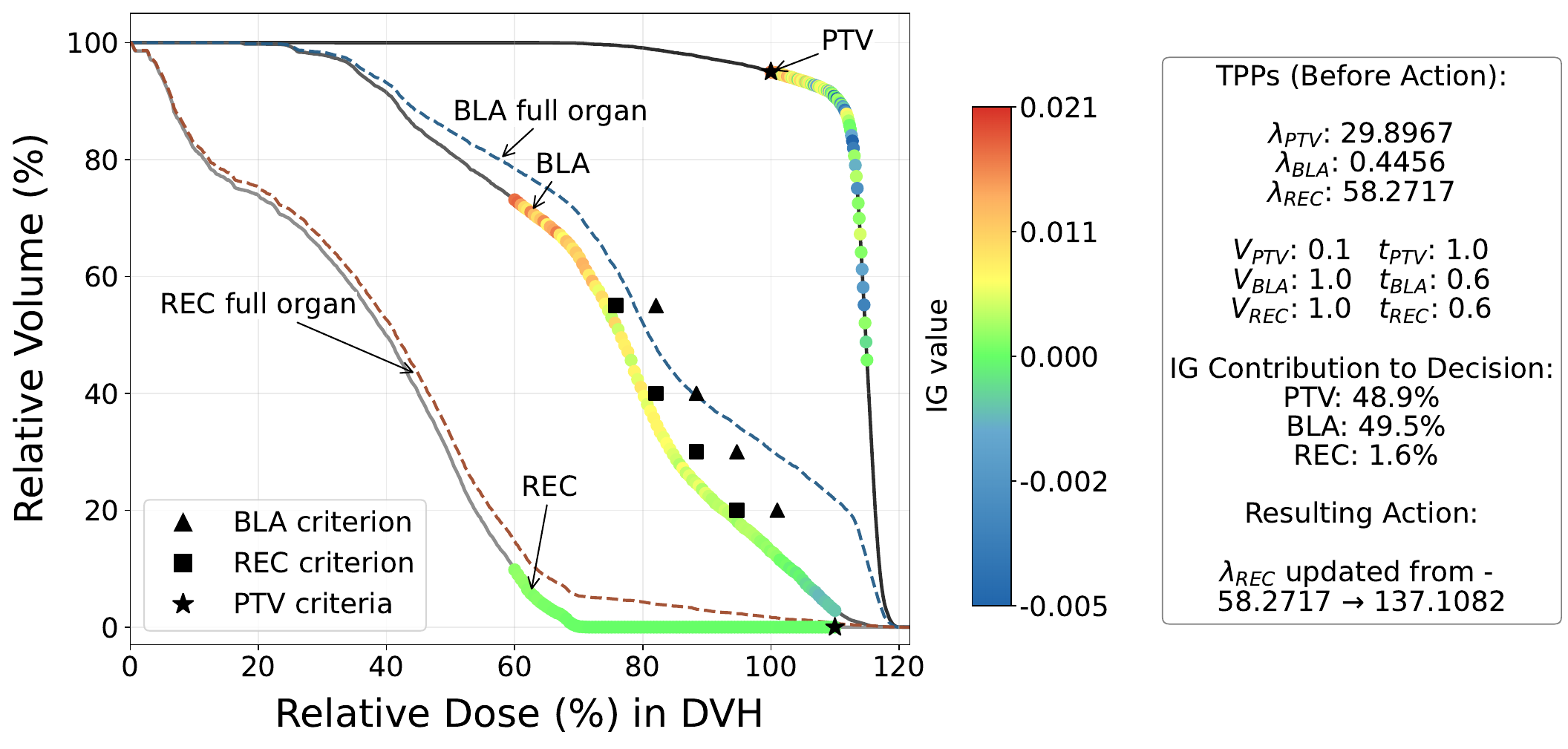}
        \end{minipage}%
        \hfill
        \begin{minipage}[c]{0.33\columnwidth}
            \centering
            \includegraphics[width=\linewidth]{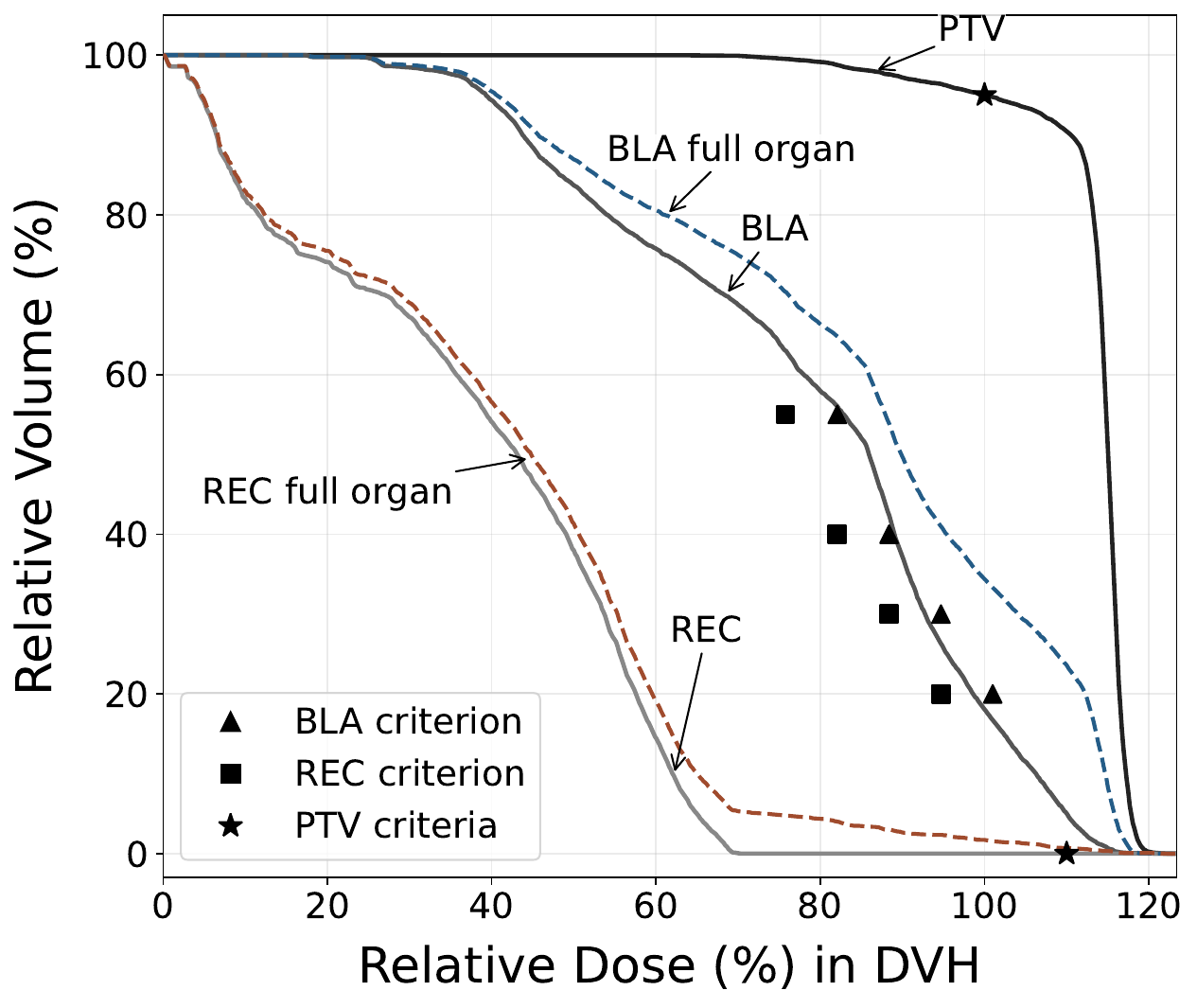}
        \end{minipage}%
    }

    \par\vspace{0.20cm}

    \makebox[\columnwidth][c]{%
        \begin{minipage}[c]{0.09\columnwidth}
            \centering
            {\scriptsize\bfseries Trained}
        \end{minipage}%
        \begin{minipage}[c]{0.57\columnwidth}
            \centering
            \includegraphics[width=\linewidth]{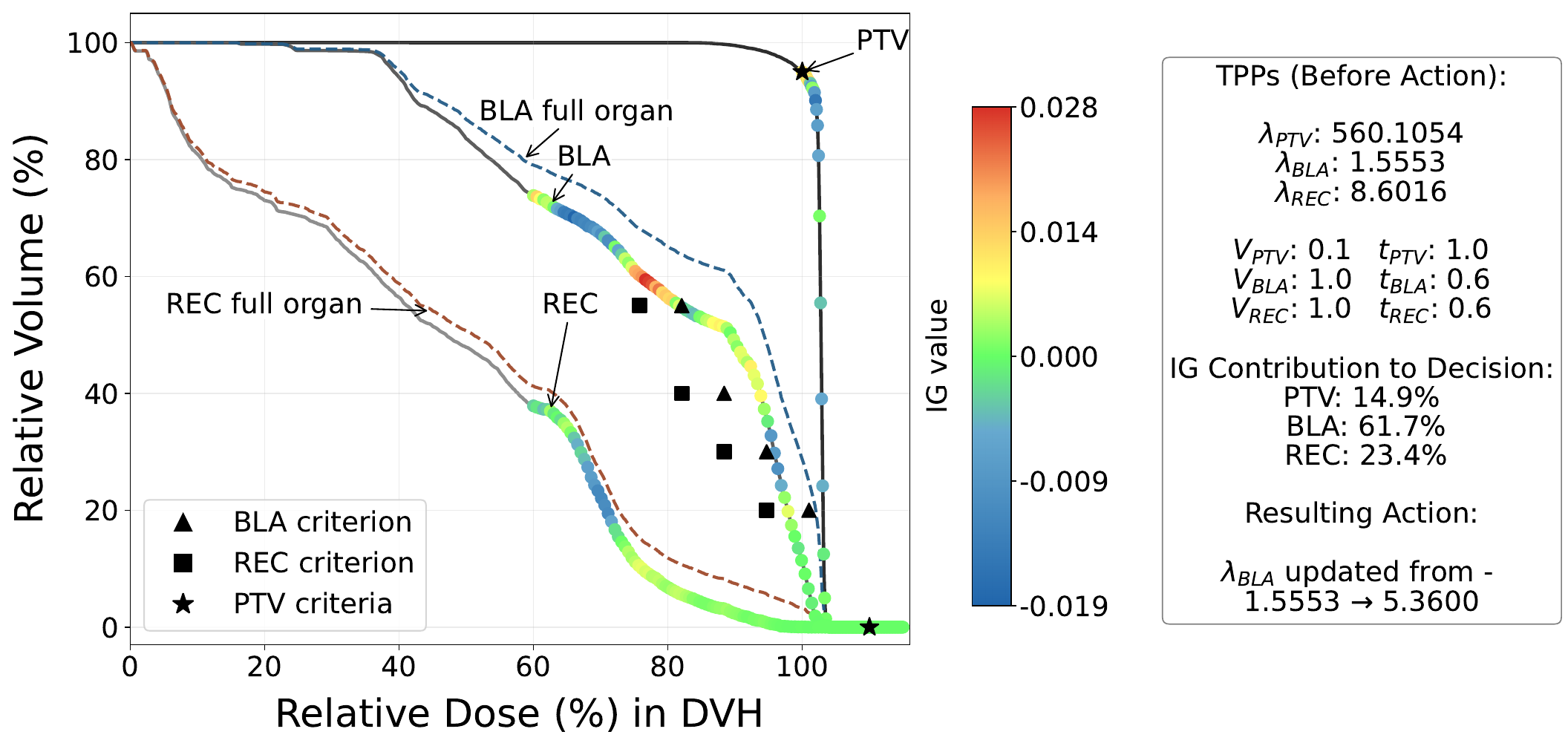}
        \end{minipage}%
        \hfill
        \begin{minipage}[c]{0.33\columnwidth}
            \centering
            \includegraphics[width=\linewidth]{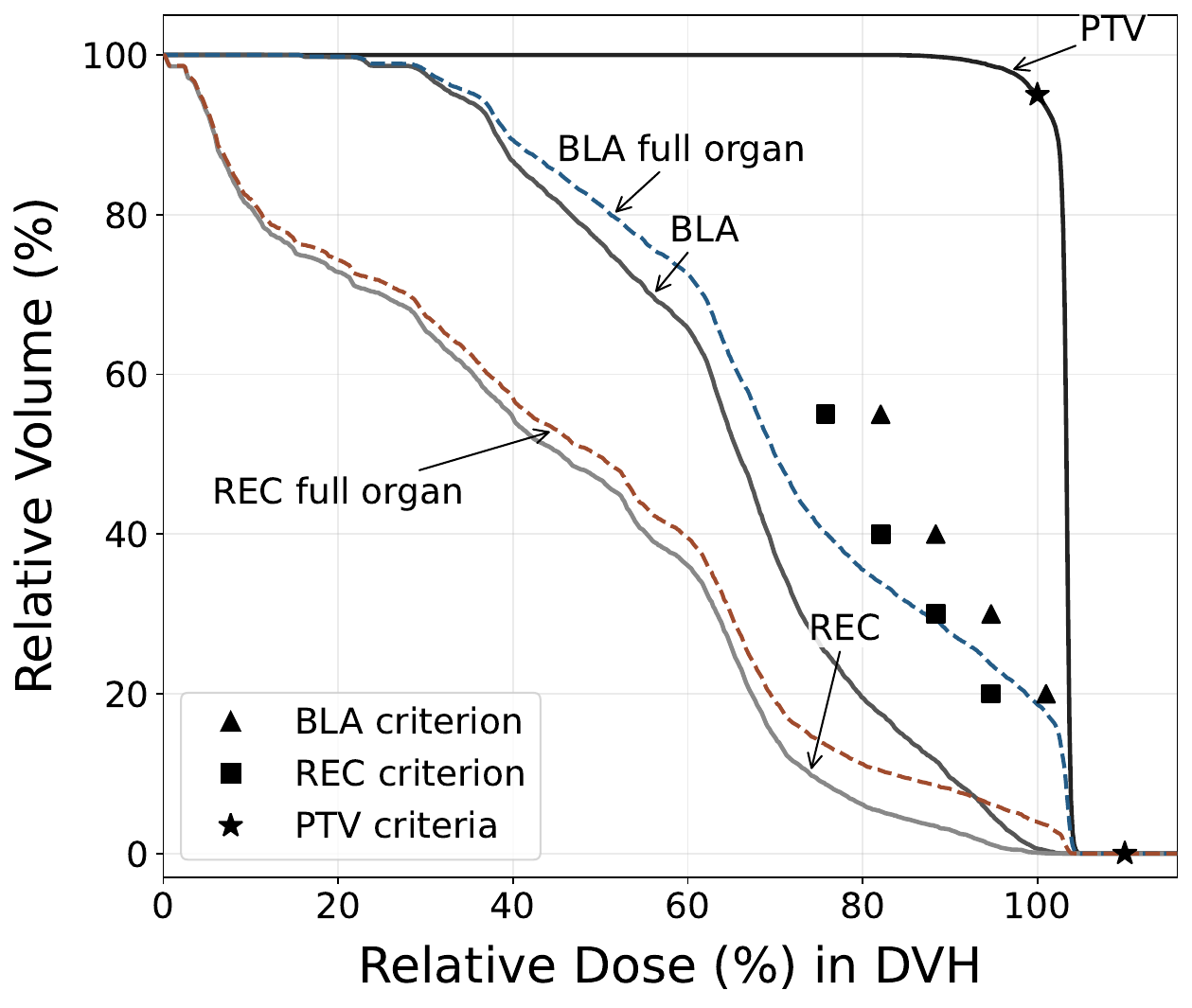}
        \end{minipage}%
    }
    \caption{Illustration of the real-time interpretability feedback. From left to right: the input DVH with the IG values overlaid as a color map; the precent structure-wise IG attribution and the resulting TPP update; and the DVH of the resulting plan. The top and bottom rows show the early-stage and trained policies, respectively. The input DVHs use non-overlapping organ volumes (solid), whereas plans are evaluated on full organ volumes (dashed). Clinical dose–volume criteria are indicated by triangles (bladder), squares (rectum) and stars (PTV).}
    \label{fig:real-time feedback}
\end{figure}
Figure 6 shows the real-time interpretability feedback for representative steps of the early-stage and trained policies. In the early-stage example, the plan had a PTV hot spot and bladder overdose, and the IG attribution was concentrated on these two structures (48.9\% and 49.5\%, respectively). Yet the agent increased $\lambda_\mathrm{REC}$ (58.3 $\rightarrow$ 137.1), leaving both violations unresolved. In the trained example, only the bladder criteria were violated, the attribution was dominated by the bladder (61.7\%), and the agent increased $\lambda_\mathrm{BLA}$ (1.6 → 5.4), lowering the bladder dose while maintaining PTV coverage. Thus, through training, the agent learned to act on the structures violating clinical criteria, and the IG feedback makes this reasoning transparent to the planner. 



\begin{table}[ht]
\centering
\caption{Structure-wise IG attributions and most frequent actions of the trained cACER agent across all planning steps of the test cases, grouped by the structures violating the clinical criteria before each action. $N$ denotes the number of planning steps included in each group.}
\label{tab:ig_violated_organ}
\resizebox{\textwidth}{!}{%
\begin{tabular}{lccccc}
\toprule
Violated Organs & N & $\mathrm{IG_{PTV, \%}}$ & $\mathrm{IG_{BLA, \%}}$ & $\mathrm{IG_{REC, \%}}$ & Most Frequent Action (\%) \\
\midrule
PTV       & 928 & $\boldsymbol{94.7 \pm 9.1}$  & $2.1 \pm 6.2$                & $3.2 \pm 4.7$                & $\uparrow\lambda_{PTV}$ (97.4) \\
BLA       & 17  & $29.5 \pm 19.0$              & $\boldsymbol{46.1 \pm 21.0}$ & $24.4 \pm 17.9$              & $\uparrow\lambda_{BLA}$ (70.6) \\
REC       & 62  & $19.0 \pm 12.2$              & $12.0 \pm 10.7$              & $\boldsymbol{69.0 \pm 17.5}$ & $\uparrow\lambda_{REC}$ (91.9) \\
PTV + BLA & 164 & $\boldsymbol{59.2 \pm 8.4}$  & $\boldsymbol{39.9 \pm 8.3}$  & $1.0 \pm 1.4$                & $\uparrow\lambda_{BLA}$ (43.9); $\downarrow\lambda_{BLA}$ (50.0) \\
PTV + REC & 34  & $\boldsymbol{81.4 \pm 14.0}$ & $1.1 \pm 1.6$                & $\boldsymbol{17.5 \pm 14.3}$ & $\uparrow\lambda_{PTV}$ (76.5) \\
BLA + REC & 18  & $11.7 \pm 6.2$               & $\boldsymbol{20.0 \pm 18.3}$ & $\boldsymbol{68.3 \pm 19.9}$ & $\uparrow\lambda_{REC}$ (83.3) \\
\bottomrule
\end{tabular}}

\end{table}

Table~\ref{tab:ig_violated_organ} summarizes the structure-wise IG attributions of the trained cACER agent across all planning steps of the test cases, grouped by the structures violating the clinical criteria before each action. When a single structure was violated, the attribution was concentrated on that structure, and the agent most frequently increased its weighting factor. This pattern was most evident for PTV violations, which accounted for 928 of the 1223 planning steps. In these steps, the PTV received $94.7 \pm 9.1\%$ of the attribution, and the agent increased $\lambda_\mathrm{PTV}$ in $97.4\%$ of these steps. When two structures were violated simultaneously, the attribution was shared between them, with the violated structures together accounting for >88\% of the total IG. In these cases, the agent typically acted on one of the two violated structures, increasing $\lambda_\mathrm{PTV}$ in $76.5\%$ of PTV + REC violations and $\lambda_\mathrm{REC}$ in $83.3\%$ of BLA + REC violations. For PTV + BLA violations, the agent either decreased ($50.0\%$) or increased ($43.9\%$) $\lambda_\mathrm{BLA}$. Because decreasing $\lambda_\mathrm{BLA}$ raises the relative priority of the PTV, this suggests that the agent resolved the conflict between the two structures by prioritizing either the target or the bladder, depending on the plan state. Overall, these results show that the agent's decisions were driven primarily by the violated structures and that its actions were consistent with resolving those violations.

\begin{figure}[!htbp]
    \centering
    \includegraphics[width=1.0\linewidth]{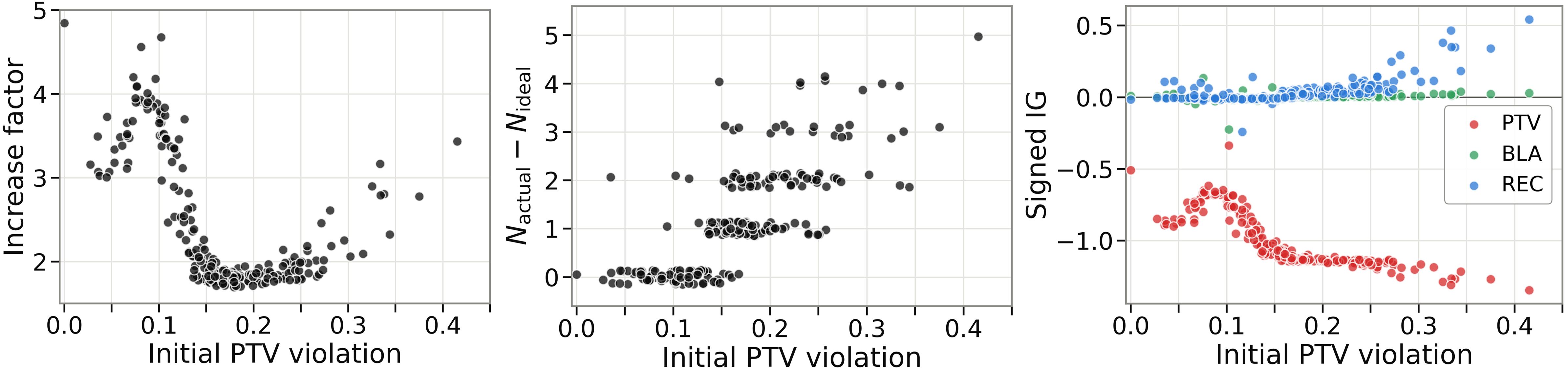}
    \caption{Relationship between the magnitude of the initial PTV violation and the agent's action, planning efficiency, and decision rationale, for test cases that started with a PTV violation. Left: the factor by which the agent increased $\lambda_\mathrm{PTV}$ in response to the initial violation. Middle: the difference between the actual number of planning steps and the ideal number of steps that the agent required to complete the plan. Right: the signed IG attributions of the PTV, bladder (BLA) and rectum (REC) underlying the agent's action.}
    \label{fig:7}
\end{figure}

We then examined how the magnitude of the initial PTV violation, which dominated the test scenarios, related to the agent's action magnitude and planning efficiency, and which structures drove this relationship according to the IG attributions. The result is shown in Figure \ref{fig:7}. For small violations (below ~0.1, i.e., $D_\mathrm{0.03cc}$ below ~117\% of the prescription), the agent increased $\lambda_\mathrm{PTV}$ by large factors of approximately 3–4, whereas for larger violations, the increase factor dropped to a moderate level of approximately 1.8–2.0, rising again only for the few cases above ~0.28 (Figure \ref{fig:7}, left). The excess planning step plot (Figure \ref{fig:7}, middle) showed that cases with small violations were typically resolved in the ideal number of planning steps, whereas moderate adjustments at larger violations usually required several additional steps. Overall, the agent required no more than one additional step beyond the ideal steps in 66.8\% of the planning cases, and no more than two additional steps in 88.7\% of the cases, indicating moderate TPP adjustments remained relatively efficient. The signed IG values (Figure~\ref{fig:7}, right) show that the changes in action magnitude were driven mainly by the PTV attribution, while the rectum attribution became positive at large violations and raised the increase factor in this range.
\section{Discussion}

In this study, we developed a continuous-action DRL agent (cACER) for automated inverse treatment planning of prostate cancer. With a single continuous action, the agent selects which TPP to adjust and by how much, so the adjustment magnitude is no longer restricted to predefined discrete values. Although trained on a single patient, cACER generalized well to 49 independent test patients with five random TPP initializations per patient. It achieved the same plan quality as the discrete ACER agent (final plan score 8.9 ± 0.5, with 97.1\% of cases reaching the maximum score) while requiring less than half the number of planning steps ($4.3 \pm 2.1$ vs. $9.3 \pm 4.0$, $p < 0.001$). Furthermore, although both agents achieved the same plan score, they converged to different dosimetric trade-offs, with cACER placing greater priority on controlling PTV hot spots. Integrated gradients analysis showed that the agent's decisions were driven mainly by the structures violating the clinical criteria, and that the magnitude of its adjustments scaled with the severity of the violation, as demonstrated for the PTV, indicating that cACER learned interpretable, violation-dependent planning strategies. 

One contribution of this study is to demonstrate that a continuous action formulation improves the planning efficiency of DRL-based treatment planning without compromising plan quality. By allowing the TPPs to be adjusted by variable magnitudes within a single step, cACER substantially reduced the ideal number of steps, which represents the minimum number of adjustments needed to reach the final TPPs, compared with discrete ACER (3.1 vs. 8.1). Both agents required approximately 1.2 steps more than their respective ideal, indicating that they made a similar number of unnecessary adjustments. The efficiency gain of cACER therefore came from its lower ideal number of steps, that is, from its ability to make larger adjustments per step. These results indicate that the design of the action space, in addition to the decision-making policy, plays an important role in improving efficiency of DRL-based treatment planning.

Another contribution of this study is to show that the decisions of a continuous-action agent remain explainable. Moving from discrete to continuous actions could make the agent's decisions harder to interpret, because the action no longer corresponds to a fixed, predefined adjustment. However, the IG analysis showed that cACER's decisions were consistent with the reasoning of a human planner. The agent focused on the structures that violated the clinical criteria and balanced competing structures when multiple violations occurred. Such transparency is important for clinical translation, where clinicians need to understand and trust automated planning decisions.

Despite these advances, the proposed framework retains certain limitations that motivate future work. First of all, the relationship between action magnitude and violation magnitude (Figure~\ref{fig:7}) deserves closer examination. For large initial PTV violations, the agent increased $\lambda_\mathrm{PTV}$ only moderately, at the cost of additional planning steps. While this behavior may reflect a learned conservative strategy to avoid compromising adjacent OARs, it may also arise from potential network design limitations. Fundamentally, the reward structure does not penalize additional steps. Because the reward is based on the change in plan score and the discount factor is close to 1 (0.99), a longer path to the maximum score earns nearly the same return as a shorter one. Furthermore, early actions in long trajectories are difficult to learn, a challenge known as the credit assignment problem in reinforcement learning~\cite{sutton2018reinforcement}. At high-violation states, a moderate adjustment often does not change the plan score immediately, so the learning signal for that action is small and noisy. This effect is amplified by our replay sampling strategy, which trims sampled trajectory segments to a common length by retaining only their final steps, causing the early steps of long trajectories to be used in fewer updates. Beyond these reward and sampling challenges, our action space relies on a single continuous variable to encode both the selected TPP and its adjustment magnitude. This piecewise, one-dimensional design means the maximum adjustment interval for one TPP lies immediately adjacent to the interval of another. Consequently, sampling near these boundaries during training introduces sharp discontinuities in both TPP updates and reward signals, penalizing and discouraging the agent from executing large adjustments.

These factors may also contribute to the fluctuating validation performance of cACER during training (Figure~\ref{fig:convergence}), a challenge widely reported in continuous-action reinforcement learning~\cite{henderson2018deep, haarnoja2018soft, fujimoto2018addressing}. Future work could address these limitations by introducing a per-step penalty or a lower discount factor, and performing on-policy updates on complete trajectories~\cite{wang2017sample}. We can also redesign the action space, for instance, by separating TPP selection from adjustment magnitude. More stable continuous-control algorithms, such as soft actor-critic (SAC)~\cite{haarnoja2018soft}, could also be adopted.

Another limitation of this study is that the agent currently tunes one TPP at a time, whereas a human planner routinely adjusts multiple parameters simultaneously, exploiting the interactions between them to reach a satisfactory plan more efficiently. Extending the framework to support simultaneous multi-TPP adjustment, each tunable continuously at any step size, is a natural and important next step. Furthermore, the current agent was trained using a fixed set of planning criteria for a single treatment site on an in-house TPS for fluence map optimization. This limits its generalizability to the diverse clinical scenarios encountered in a a typical radiotherapy clinic. Because fluence-based plans require conversion into deliverable MLC segments, a process that may inherently degrade plan quality, developing agents capable of multi-site planning with variable dosimetric criteria and integrating them with commercial, deliverable planning systems is a critical direction for future research. Finally, we plan to extend our explainability framework beyond action attribution to examine how training data characteristics directly influence the agent's learned behavior, linking data quality to planning accuracy and efficiency. Together, these directions point toward a generalizable, efficient, and transparent DRL-based treatment planning system suited for real-world clinical workflows.

\section{Conclusions}

In this study, we developed a continuous-action DRL agent (cACER) for automated prostate cancer treatment planning, paired with an EXAI module for action transparency. Testing results show that cACER achieved the same plan quality as the discrete ACER agent while requiring less than half the number of planning steps. Furthermore, EXAI analysis successfully showed that the agent's decisions remain interpretable. Overall, we demonstrate that cACER improves planning efficiency without compromising plan quality, while the EXAI module provides the transparency required for clinical evaluation.



\vspace{6pt} 

\authorcontributions{Conceptualization, M.A. and Y.C.; methodology, G.S., M.A. and Y.C.; software, G.S. and M.A.; validation, Y.C.; formal analysis, G.S., M.A., Y.C.; investigation, G.S., M.A.; resources, Y.C.; data curation, G.S., M.A.; writing---original draft preparation, G.S., M.A.; writing---review and editing, G.S., M.A. and Y.C.; visualization, G.S., M.A., Y.C.; supervision, M.A. and Y.C.; project administration, Y.C.; funding acquisition, Y.C. All authors have read and agreed to the published version of the manuscript.}

\funding{This research was partially supported by the UT system Rising Stars fund.}

\institutionalreview{Not applicable.}

\informedconsent{Not applicable.}

\dataavailability{The original contributions presented in this study are included in the article. Further inquiries can be directed to the corresponding author.}

\acknowledgments{During the preparation of this manuscript/study, the author(s) used ChatGPT and Claude for the purposes of internet search, code-base search, code syntax validation and initial draft code generation for visualizations. The authors have reviewed and edited the output and take full responsibility for the content of this publication.}

\conflictsofinterest{The authors declare no conflicts of interest.} 

\begin{adjustwidth}{-\extralength}{0cm}

\reftitle{References}


\bibliography{references}
\end{adjustwidth}
\end{document}